\documentclass{article}
\usepackage[preprint]{cpal_2027}
\usepackage{url}
\usepackage{booktabs}
\usepackage{graphicx}
\usepackage{amsmath}

\title{Pointwise KL Clipping and Late-Training Drift\\in On-Policy Self-Distillation}

\author{Shangquan Sun \quad Ting Gong \quad Ruoyu Chen \quad Siyuan Liang\\[2pt]NTU \quad UMich \quad MSU}

\begin{document}
\maketitle

\begin{abstract}
On-policy self-distillation (OPSD) fine-tunes a reasoning model on its own sampled solutions, with the same model, shown the reference solution, acting as the teacher. Its gains are fragile: accuracy improves for about a hundred steps and then falls. Training Qwen3-1.7B and 4B with LoRA on competition math, we find two properties of the recipe that shape this behaviour. First, the published loss caps every term of its per-token KL divergence. In our measurements the cap hits the teacher's preferred token at more than a third of positions, and there it reverses the training signal: the student is pushed away from that token. Yet replacing the cap's backward rule with one that keeps the signal makes the student 5 to 7 points worse, so how the cap passes gradient matters. Second, as accuracy falls, the weights drift steadily in one direction instead of oscillating, moving past a better point. A smaller learning rate chosen on held-out problems largely avoids the decline and raises the final 1.7B score from 38.1 to 41.0; at that rate, none of the interventions we test helps. Half of the twelve recent papers we examined report the best checkpoint on the test set, which hides the decline. We recommend reporting the final checkpoint at a learning rate chosen on held-out data.
\end{abstract}

\section{Introduction}
A model that has seen the solution to a problem can judge a candidate answer better than one that has not. On-policy self-distillation builds a training signal from this gap~\cite{zhao2026self}. The student, a language model, attempts a problem; a frozen copy of the same model reads the reference solution and scores every token of the attempt; the student is then trained to agree with the copy. No reward model and no external teacher are needed, and with low-rank adaptation (LoRA)~\cite{hu2021lora} the public recipe trains a 1.7B model in about an hour and improves the competition-math scores of Qwen3 models~\cite{yang2025qwen3}. A growing family of methods builds on it by reweighting tokens, changing what the teacher sees, or shortening the rollouts~\cite{yang2026matching,xu2026tip,tan2026paint,zhang2026full}.

The gains of this recipe do not last. The original paper notes that training for more than about 100 steps can lead to collapse~\cite{zhao2026self}, and later work reports accuracy that keeps declining~\cite{shen2026purified}. Most papers in the family sidestep the problem by reporting the best checkpoint seen during training. Two questions follow. Why does accuracy fall when the teacher and the training problems stay the same? And when a refinement reports a gain, does the gain come from the refinement or from how far training was allowed to go?

\begin{figure}[t]
\centering
\includegraphics[width=\linewidth]{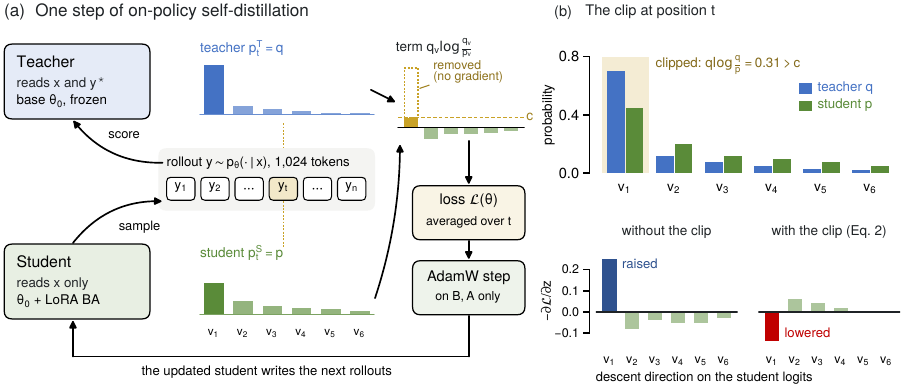}
\caption{(a) One training step. The student samples a rollout; at each position $t$ the frozen teacher, which also reads the solution, gives $p^T_t$. Each vocabulary term is capped at $c$, and the part above $c$ passes no gradient; AdamW then updates only the LoRA factors. (b) Equation~\ref{eq:grad} at the same toy position (illustrative values). Only the teacher's top token $v_1$ exceeds the cap. Without the cap, a gradient step raises the student's logit for $v_1$, toward the teacher; with the cap, it lowers that logit and moves probability to the other tokens, so the student is pushed away from the teacher's preferred token. Table~\ref{tab:clamp} gives how often this happens.}
\label{fig:overview}
\end{figure}

A further detail of the recipe turns out to matter. Its loss is not the plain Kullback--Leibler (KL) divergence between teacher and student: every term of the divergence is capped at a small constant, a choice the original paper motivates by a few stylistic tokens with very large divergence~\cite{zhao2026self}. Because the student generates its own training data (Figure~\ref{fig:overview}a), what each update teaches and how far the updates move the student together decide where training ends. We therefore study both, following controlled re-evaluations in other areas of machine learning~\cite{henderson2018deep,lucic2018gans,melis2017state,musgrave2020metric}: we measure what the capped loss does to the gradient at single tokens, track how the weights move during training, and retrain under controlled changes, choosing the learning rate on held-out problems rather than on the test set.

Our contributions are as follows.
\begin{itemize}\setlength{\itemsep}{2pt}\setlength{\topsep}{2pt}
\item We show that the clipped loss does more than limit a few large terms. At more than a third of the positions we measure, the teacher's preferred token is capped, and the remaining terms then lower the student's score for it (Figure~\ref{fig:overview}b). Yet a variant with the same loss value that keeps the teacher's signal trains clearly worse students, also when its weights move as far, so the way the cap passes gradient matters.
\item We show that the decline coincides with a steady drift of the weights. Late in training they keep moving in nearly the same direction rather than oscillating, so the final checkpoint has gone past a better one; weight averaging and early stopping help mainly by returning to an earlier point, and a learning rate chosen on held-out problems largely avoids the decline.
\item We show that this drift confounds comparisons between refinements. The micro-batch size alone changes the final score as much as several refinements do; the interventions we test, which resemble published refinements, improve the official recipe by up to 4.4 points but no longer help once the learning rate is tuned; and half of twelve recent papers report checkpoints chosen on the test benchmarks. We recommend comparing methods at a learning rate chosen on held-out problems and reporting the final checkpoint.
\end{itemize}

\section{Related work}\label{sec:related}
\paragraph{On-policy and self-distillation.} Knowledge distillation trains a student on a teacher's output distribution~\cite{hinton2015distilling,kim2016sequence,sun2024logit}, also between copies of one architecture~\cite{furlanello2018born}. On-policy variants compute the loss on the student's samples~\cite{agarwal2024policy,gu2024minillm,ko2024distillm,song2026survey,li2026rethinking}, as interactive imitation learning does~\cite{ross2011reduction}. Privileged information can be distilled~\cite{lopez2015unifying}, so a model can teach itself with extra context~\cite{snell2022learning,yang2024self,zhao2026self,shenfeld2026self,hubotter2026reinforcement,yang2026self,penaloza2026privileged}. Related self-improvement learns from correct samples or rewards~\cite{zelikman2022star,shao2024deepseekmath,guo2025deepseek,yu2026dapo}. Refinements select tokens~\cite{xu2026tip,wang2026not,liu2026teacher}, shorten or truncate rollouts~\cite{zhang2026full,ziheng2026less}, add alternative tokens~\cite{liu2026your}, or control what the teacher sees~\cite{tan2026paint,han2026adaptive,yang2026matching}. The per-term clip was introduced with OPSD~\cite{zhao2026self}; we analyse its gradient and test its backward rule. In the closest audit, \citet{qiu2026privileged} study OPSD on the same Qwen3 models and LoRA recipe, use the 0.05 clip in their main comparisons, report a late decline and attribute retention to how the teacher's target is built; a single-seed sweep in their appendix also finds the published threshold ahead of smaller and larger ones and of the unclipped loss. They do not analyse the clip's gradient or change its backward rule at a fixed loss value, nor do they measure the weight trajectory. \citet{green2026policy} explain thinking collapse under full fine-tuning with a symmetric Jensen--Shannon divergence loss as over-automatisation. \citet{zhu2026shared} shows, for selective on-policy distillation with a larger teacher, that method rankings change with the shared learning rate although realized AdamW update sizes track the rate, and recommends reporting a method-by-rate grid; we find the same entanglement in OPSD and add held-out rate selection and measured trajectories. Several reports find that OPSD can lower accuracy~\cite{kim2026does,wang2026denser,kaur2026rethinking,li2026diagnosing,peng2026diagnosing,shen2026purified}.

\paragraph{Update size and re-evaluation.} Distance penalties~\cite{xuhong2018explicit}, trust regions~\cite{xing2026trust} and LoRA's lower forgetting~\cite{biderman2024lora} bound the update; our results suggest that for OPSD the drift along one direction matters more than the distance from the initial weights. Our controls follow re-evaluations in other areas~\cite{henderson2018deep,lucic2018gans,melis2017state,musgrave2020metric,wang2026same} and analyses of seed and evaluation variance~\cite{dodge2020fine,bouthillier2021accounting,agarwal2021deep,hochlehnert2025sober}.

\section{Background and setup}\label{sec:bg}
Let $x$ be a problem, $y^\star$ a reference solution and $\theta$ the LoRA parameters added to a frozen base model $\theta_0$. The student $p_\theta(\cdot\mid x,y_{<t})$ sees the problem; the teacher $p_{\theta_0}(\cdot\mid x,y^\star,y_{<t})$ is the base model with the reference solution in its context. At every step the current student samples rollouts $y$, truncated at 1,024 tokens, and is updated on
\begin{equation}
\mathcal{L}(\theta)=\frac{1}{N}\sum_{t=1}^{N}\sum_{v\in\mathcal{V}}\min\!\Big(p^{T}_t(v)\log\frac{p^{T}_t(v)}{p^{S}_t(v)},\;c\Big),
\label{eq:loss}
\end{equation}
with teacher and student distributions $p^T_t$, $p^S_t$ at position $t$ and $c=0.05$. The rollouts come from the student, so the training distribution moves with $\theta$.

\paragraph{Recipe.} We follow the public recipe: LoRA rank 64, $\alpha{=}128$ on all attention and MLP projections, AdamW~\cite{loshchilov2017decoupled} at $\eta_0=5\times10^{-6}$ decayed linearly to zero over 300 steps, effective batch 32, gradient clipping 0.1, 30k OpenThoughts math problems~\cite{guha2026openthoughts}, checkpoints every 50 steps, non-thinking training rollouts and thinking-mode evaluation. Our reproduction is within 0.7 points of the published OPSD numbers at 1.7B on all three benchmarks. Training uses DeepSpeed ZeRO-2~\cite{rajbhandari2020zero} and a vLLM engine~\cite{kwon2023efficient} on the training GPUs.

\paragraph{Evaluation.} AIME24, AIME25 and HMMT25 (30 problems each), 12 samples per problem at temperature 1.0 and 38,912 tokens, metric Avg@12; we report their mean. Unless stated, scores are at step 300 and average seeds 42 and 123. For held-out selection we use the 60 problems of AIME 2022 and 2023, which appear in no test score. The untrained models score 35.2 (1.7B) and 61.2 (4B) on the test benchmarks and 40.5 (1.7B) on the held-out problems.

\paragraph{Update size.} The cumulative learning rate after step $k$ is $S_k=\sum_{i\le k}\eta_i/\eta_0$, where $\eta_i$ is the learning rate at step $i$ and $\eta_0$ the official initial rate, so $S$ counts steps at the official initial rate; a full official run spends $S=150$, and a third of the rate spends 50. We also report the Frobenius norm of all LoRA $B$ matrices at step 300.

\section{What the clip teaches}\label{sec:clamp}
Equation~\ref{eq:loss} clips each vocabulary term at $c$, and a clipped term passes no gradient. At one position, write $q=p^T_t$, $p=p^S_t$, $z$ for the student's logits, $A$ for the set of unclipped terms and $M=\sum_{v\in A}q_v$ for their teacher mass. Ignoring the sampling temperature,
\begin{equation}
\frac{\partial\mathcal{L}_t}{\partial z_j}=M\,p_j-\mathbf{1}[j\in A]\,q_j,
\label{eq:grad}
\end{equation}
while the unclipped loss gives $p_j-q_j$. A term is clipped only if $q_j\log(q_j/p_j)>c>0$, hence $q_j>p_j$: without the clip, gradient descent raises $z_j$; with it, descent lowers $z_j$ whenever $M>0$. We measured its effect on 256 of the student's own rollouts at steps 50, 150, 200 and 300 of an official seed-42 run and at the end of an $\eta_0/2$ run (Table~\ref{tab:clamp}, Appendix~\ref{app:clamp}). At 45 to 47\% of positions, at least one term is clipped, and the clipped terms carry 30 to 32\% of the teacher's probability mass. At 36 to 39\% of positions the teacher's most likely token, with mean teacher probability 0.70, is among them. By Equation~\ref{eq:grad}, at every such position the local gradient lowers the student's logit for that token. The clipped gradient is also much smaller than the unclipped one and points elsewhere: the batch gradient norm is 0.053 to 0.059 with the clip and 1.00 to 3.59 without it at the official rate, and the two directions have cosine 0.08 to $-0.19$. These fractions do not grow during training; the size of the removed gradient does.

Keeping the direction does not help. We replaced the clip by a bound with the same value that rescales each over-limit term instead of zeroing its gradient, so that the term keeps its sign, and left everything else unchanged. It scores 33.4 at $\eta_0$ (two seeds) against 38.1, and 35.4 and 36.1 on AIME22 and AIME23 against 44.2 and 40.7; at $\eta_0/2$ it scores 34.7 against 41.0, and 40.1 and 37.8 on AIME22 and AIME23 against 48.1 and 44.9 (two seeds each). Its gradient is still small (norm 0.057 against 0.044 clipped and 0.49 unclipped, on its own rollouts) and only partly aligned with the unclipped one (cosine 0.22). The replacement also changes how far the weights move: at $\eta_0/2$ its final update norm $\|\Delta W_{300}\|$ is 0.66 against 0.82 for the clip. Raising its rate to $4.1\times10^{-6}$ brings the final norm to within 2\% of the clip's (0.834 against 0.818), yet it scores 33.6 (two seeds) against 41.0, so the gap is not explained by the size of the final displacement. The match holds at the endpoint only (the bounded run moves 41\% farther in the first 50 steps), so we attribute the gap to the backward rule as a whole rather than to the direction of the top-token gradient alone. We report the clip as a property of the published loss: the objective that OPSD optimizes is not a bounded version of matching the teacher, and restoring the direction of the removed terms made the student worse in every run we trained. We do not have an explanation of why the clipped gradient works better.

\begin{table}[t]
\centering\small
\caption{Effect of the per-term clip, Qwen3-1.7B, 256 own rollouts per checkpoint, official seed-42 run and the final $\eta_0/2$ adapter.}
\label{tab:clamp}
\setlength{\tabcolsep}{4pt}
\begin{tabular}{lccccc}
\toprule
 & \multicolumn{4}{c}{$\eta_0$, step} & $\eta_0/2$\\
\cmidrule(lr){2-5}
 & 50 & 150 & 200 & 300 & 300\\
\midrule
Positions with a clipped term & 0.465 & 0.464 & 0.454 & 0.463 & 0.456\\
Teacher mass on clipped terms & 0.321 & 0.308 & 0.302 & 0.307 & 0.303\\
Teacher's top token clipped & 0.394 & 0.374 & 0.356 & 0.358 & 0.372\\
Gradient norm, no clip & 1.00 & 1.87 & 2.60 & 3.59 & 1.17\\
Gradient norm, clip & 0.058 & 0.056 & 0.053 & 0.059 & 0.059\\
Cosine, clip vs.\ no clip & 0.08 & $-0.13$ & $-0.13$ & $-0.19$ & $-0.11$\\
\bottomrule
\end{tabular}
\end{table}

\section{What checkpoint selection hides}\label{sec:audit}
We read the experimental sections of twelve recent papers that propose or analyse on-policy distillation for reasoning (Table~\ref{tab:audit}). Six report the best of several saved checkpoints on the benchmarks they evaluate, three of them chosen separately for each benchmark; two use a fixed step or the mean of the last evaluations; four do not state the rule. None describes a held-out set for choosing checkpoints or hyperparameters. One reports more than one seed, and one copies its baseline rows from an earlier paper. The decline is visible in the same literature: the OPSD paper notes that ``training for longer than 100 steps can lead to performance collapse''~\cite{zhao2026self}, and later work shows accuracy that ``continues to decline''~\cite{shen2026purified}.

\begin{table}[t]
\centering\footnotesize
\setlength{\tabcolsep}{5pt}
\caption{Reporting rules in recent work, from the experimental sections and appendices of each paper. --: not found.}
\label{tab:audit}
\begin{tabular}{lll}
\toprule
Paper & Reported checkpoint & Seeds\\
\midrule
OPSD~\cite{zhao2026self} & best per benchmark within 100 steps, and step 100 & --\\
PAINT~\cite{tan2026paint} & best within 100 steps, evaluated every 20 & --\\
USD~\cite{yang2026matching} & best per benchmark, saved every 50 steps & --\\
Adaptive exposure~\cite{han2026adaptive} & best per benchmark within 100 steps; baselines copied & --\\
Purified OPSD~\cite{shen2026purified} & best, evaluated every 50 steps up to 200 & --\\
Early-stopped rollouts~\cite{ziheng2026less} & baseline: peak across training & --\\
Position-weighted~\cite{liu2026teacher} & step 100 & 1\\
Partial rollouts~\cite{zhang2026full} & mean of the last 10 evaluations & --\\
TIP~\cite{xu2026tip}, LGR~\cite{liu2026your}, token teachability~\cite{wang2026not} & -- & --\\
Thinking-model analysis~\cite{kaur2026rethinking} & -- & 3\\
\bottomrule
\end{tabular}
\end{table}

\begin{figure}[t]
\centering
\includegraphics[width=\linewidth]{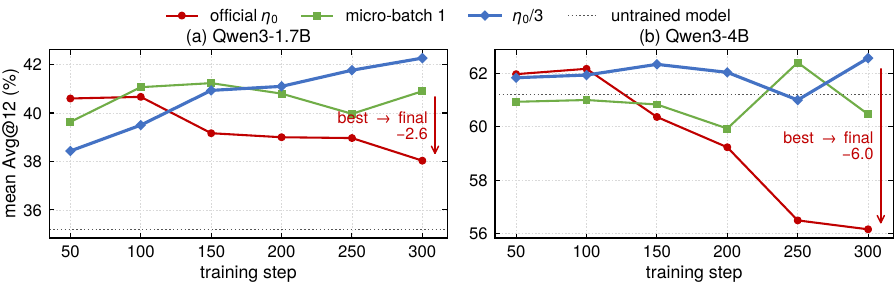}
\caption{Mean Avg@12 over AIME24, AIME25 and HMMT25 at each checkpoint (mean of 2 seeds; Qwen3-4B micro-batch 1 is seed 42). Dotted line: untrained model.}
\label{fig:curves}
\end{figure}

Table~\ref{tab:sel} applies these rules to the same runs. Under the public recipe the best checkpoint per benchmark exceeds the last one by 4.5 and 3.3 points on the 1.7B model and by 8.7 and 4.6 on the 4B model. Figure~\ref{fig:curves} shows why: OPSD reaches 40.6 at step 50 on the 1.7B model and ends at 38.1; on the 4B model it falls from 62.2 at step 100 to 56.2 at step 300, five points below the untrained 61.2. The best-checkpoint report for the same 4B runs reads 63.1. With a third of the learning rate, the last checkpoint is the best or close to it.

\begin{table}[t]
\centering\small
\caption{Reporting rules for the same runs (mean of 2 seeds). Best: maximum over six checkpoints, taken per seed and benchmark and then averaged over seeds. Sel.: checkpoint chosen on AIME24. Final: step 300.}
\label{tab:sel}
\begin{tabular}{llcccccc}
\toprule
 & & \multicolumn{3}{c}{AIME25} & \multicolumn{3}{c}{HMMT25}\\
\cmidrule(lr){3-5}\cmidrule(lr){6-8}
Model & Method & Best & Sel. & Final & Best & Sel. & Final\\
\midrule
1.7B & OPSD & 41.7 & 39.6 & 37.2 & 29.0 & 28.3 & 25.7\\
1.7B & OPSD, lr/3 & 43.8 & 42.2 & 42.2 & 28.8 & 27.9 & 27.9\\
\midrule
4B & OPSD & 69.0 & 67.1 & 60.3 & 45.0 & 43.5 & 40.4\\
4B & OPSD, lr/3 & 68.9 & 66.1 & 68.9 & 46.0 & 43.0 & 43.9\\
\bottomrule
\end{tabular}
\end{table}

\section{Where training ends}\label{sec:step}
\begin{figure}[t]
\centering
\includegraphics[width=\linewidth]{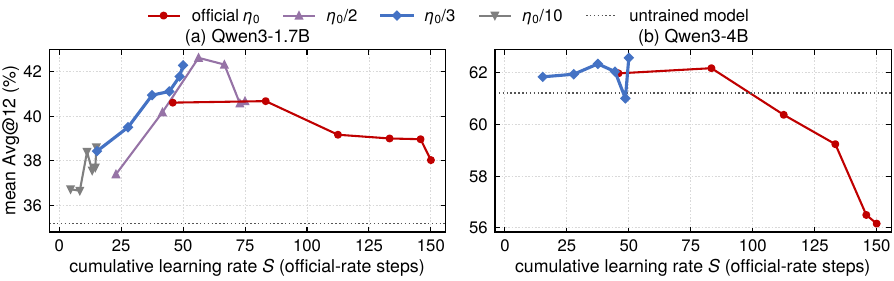}
\caption{Score of every checkpoint against the cumulative learning rate $S$, in units of steps at the official initial rate. Each run trains for 300 steps, so a run at a lower rate ends at a smaller $S$: 150 for the official rate, 75 for a half, 50 for a third and 15 for a tenth. On Qwen3-1.7B the runs rise until about $S=50$ and fall beyond 70. Dotted line: untrained model.}
\label{fig:cum}
\end{figure}

\paragraph{Decay follows the cumulative learning rate.} Figure~\ref{fig:cum} plots every checkpoint of four learning rates against $S$. On Qwen3-1.7B the runs trace one arc. Below $S=30$, the score is at most 39.5; the highest scores, 41.8 to 42.6, lie between $S=49$ and 67; beyond $S=70$ every checkpoint is at or below 40.7. The run at half the rate crosses the peak within the run, reaching 42.6 at $S=56$ and falling to 40.6 at $S=73$. The run at a tenth ends at $S=15$, on the rising side. A fixed number of steps therefore transfers poorly between rates, while a fixed amount of applied learning transfers.

Position on the arc is not the whole story. At matched $S$ the runs also differ in how far the rate has decayed: the first official checkpoint ($S=46$, rate at 83\%) scores 40.6, while the final lr/3 checkpoint ($S=50$, rate at zero) scores 42.3, and a schedule that decays to zero at step 100 ($S=50$) reaches 41.0 (seed 42; lr/3 with that seed 41.3). A run that spends the official $S=150$ in 900 smaller steps also declines, from 40.3 at step 300 to 39.4 at step 900 (seed 42). Table~\ref{tab:stop} compares recipes: stopping the official run at step 100 recovers 2.6 and 6.0 points, and the lower rate adds 1.6 and 0.3 to that on the two models.

\begin{table}[t]
\centering\small
\caption{Recipes of equal or lower cost. Mean Avg@12 over three benchmarks; $S$: cumulative learning rate.}
\label{tab:stop}
\begin{tabular}{lcccc}
\toprule
Recipe & Steps & $S$ & Qwen3-1.7B & Qwen3-4B\\
\midrule
Untrained & 0 & 0 & 35.2 & 61.2\\
OPSD, stop at 50 & 50 & 46 & 40.6 & 62.0\\
OPSD, stop at 100 & 100 & 83 & 40.7 & 62.2\\
OPSD (official) & 300 & 150 & 38.1 & 56.2\\
OPSD, decay ends at step 100 (seed 42) & 100 & 50 & 41.0 & 61.4\\
OPSD, lr/3 over 900 steps (seed 42) & 900 & 150 & 39.4 & --\\
OPSD, lr/3 & 300 & 50 & 42.3 & 62.5\\
\bottomrule
\end{tabular}
\end{table}

\paragraph{Choosing the rate without the test set.} The lower rate above was picked on the test benchmarks, the practice we criticize. Table~\ref{tab:val} repeats the choice on held-out problems. Every lower rate except a tenth beats the official one on both held-out sets and both seeds, by 3.4 to 4.1 points on the mean. The held-out mean selects half the official rate (46.5), slightly ahead of a third (45.8). The selected rate scores 41.0 on the test benchmarks with each seed, 2.9 points above the official recipe. A third of the rate scores 42.3; the 1.3-point difference between the two lower rates is within the 1.9-point spread between the seeds of lr/3 and is not resolved by the held-out problems. We therefore treat the 2.9-point gain as the honest estimate of what tuning the step size buys, and use lr/3 only as a reference point where a run at that rate exists.

\begin{table}[t]
\centering\small
\caption{Selecting the learning rate on held-out problems (AIME 2022 and 2023, 60 problems), Qwen3-1.7B, step 300, mean of 2 seeds; per-seed values in Appendix~\ref{app:val}. Test: mean over AIME24, AIME25 and HMMT25; for $\eta_0/2$ from the same runs, for the other rates from the main runs of that rate.}
\label{tab:val}
\begin{tabular}{lcccc}
\toprule
Rate & AIME22 & AIME23 & Held-out mean & Test mean\\
\midrule
Untrained & 40.3 & 40.6 & 40.5 & 35.2\\
$\eta_0$ (official) & 44.2 & 40.7 & 42.4 & 38.1\\
$\eta_0/2$ & 48.1 & 44.9 & \textbf{46.5} & 41.0\\
$\eta_0/3$ & 47.8 & 43.8 & 45.8 & 42.3\\
$\eta_0/10$ & 42.1 & 40.7 & 41.4 & 38.6$^\dagger$\\
\bottomrule
\end{tabular}\\[2pt]
{\footnotesize $^\dagger$ one seed from a separate run.}
\end{table}

\section{Late-training drift}\label{sec:fluct}
Why should a smaller step help when the training problems and the teacher are the same? Two accounts are possible. The update may drift steadily into a region where the student's rollouts teach it less, so that distance from the base model is the problem; or the late iterates may oscillate around a good point with an amplitude set by the step size, so that the final iterate is simply a bad sample. We measured the trajectory of the weights directly and tested the interventions that the two accounts treat differently (Table~\ref{tab:fluct}).

\emph{The weights drift; they do not oscillate.} Let $\Delta W_k$ be the full LoRA update $(\alpha/r)BA$ at step $k$, concatenated over all adapted matrices. In the second official run, successive 50-step changes $\Delta W_{k+50}-\Delta W_k$ have cosine $+0.67$ to $+0.81$ after step 100, and the path from step 150 to 300 through the saved checkpoints is only 7\% longer than the straight line between its ends (lr/3: 3\%, lr/10: 2\%). An oscillation would give cosines near or below zero and a much longer path. The distance moved per unit of cumulative learning rate stays between 1.08 and 1.20 ($\times10^{-2}$) after step 50 at $\eta_0$. Runs at different rates end in nearly orthogonal directions (cosine 0.02 to 0.04 between final updates), so they do not travel one shared path (Appendix~\ref{app:traj}).

\begin{table}[t]
\centering\small
\caption{Interventions on the weights at a fixed learning rate, Qwen3-1.7B. Final: last iterate of the same run. Averaging: uniform average of the LoRA updates at steps 50--300.}
\label{tab:fluct}
\begin{tabular}{llccc}
\toprule
Rate & Intervention & Seeds & Final & With intervention\\
\midrule
$\eta_0$ & weight averaging & 1 & 37.7 & 40.2\\
$\eta_0/3$ & weight averaging & 1 & 41.9 & 40.4\\
\midrule
$\eta_0$, second run$^\dagger$ & weight averaging & 1 & 39.0 & 40.8\\
$\eta_0$, second run$^\dagger$ & averaging steps 200--300 only & 1 & 39.0 & 39.2\\
$\eta_0$, second run$^\dagger$ & averaging steps 50--150 only & 1 & 39.0 & 41.2\\
$\eta_0$, second run$^\dagger$ & checkpoint at step 150 & 1 & 39.0 & 41.3\\
\midrule
$\eta_0$ & EMA ($\beta{=}0.99$) weights, EMA rollouts & 2 & 38.5 & 41.1\\
\midrule
$\eta_0$ & cap on the norm of $B$ ($R{=}0.45$ / $0.61$ / $0.8$) & 1 & 37.7 & 39.6 / 38.6 / 38.6\\
$\eta_0/3$ & cap on the norm of $B$ ($R{=}0.45$) & 2 & 42.3 & 40.7\\
$\eta_0$ & shrink final update by 0.75 / 0.5 (AIME24) & 1 & 51.1 & 47.2 / 48.3\\
\bottomrule
\end{tabular}\\[2pt]
{\footnotesize $^\dagger$ seed 42, 2 GPUs $\times$ micro-batch 4 $\times$ accumulation 4.}
\end{table}

\emph{Averaging helps only when steps are large.} A uniform average of the six saved updates~\cite{izmailov2018averaging,wortsman2022model,kaddour2022stop} raises the official run from 37.7 to 40.2, and a second official run with another GPU layout from 39.0 to 40.8, but lowers the lr/3 run from 41.9 to 40.4. In the second run, averaging only steps 200--300 gives 39.2, averaging only steps 50--150 gives 41.2, and the step-150 checkpoint alone scores 41.3. An exponential moving average used both for the rollouts and for evaluation gives 41.1 against 38.5 for the student weights of the same two runs; the rollouts from the averaged weights do not by themselves help the student. Averaging helps by returning to an earlier point of a steady drift, as early stopping does; it does not remove an oscillation.

\emph{Distance is not the problem.} Rescaling the LoRA $B$ matrices after every step so that their joint norm stays below $R$ leaves the official run at 38.6 to 39.6, and the same cap at lr/3 costs 1.6 points. Shrinking the final official update toward the base model lowers AIME24 from 51.1 to 47.2 and 48.3. A smaller adapter is not a better one; the direction reached by large steps is.

\begin{figure}[t]
\centering
\includegraphics[width=\linewidth]{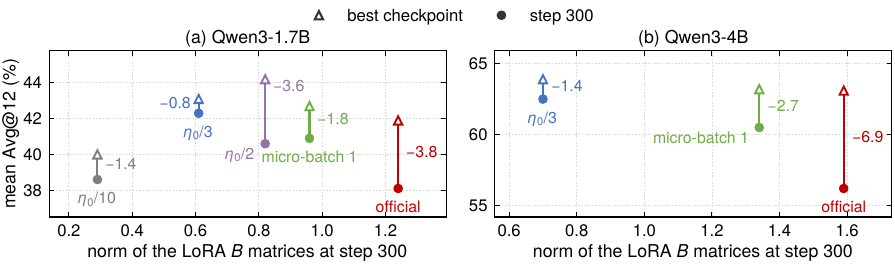}
\caption{Best-checkpoint and final scores against the final norm of the LoRA $B$ matrices (Appendix~\ref{app:norm}). The vertical bar is the score lost between the best checkpoints and step 300.}
\label{fig:norm}
\end{figure}

\emph{The adapter norm follows the step.} At step 300 the norm of the $B$ matrices is 1.24, 0.82, 0.61 and 0.29 for the official rate, a half, a third and a tenth on the 1.7B model, and 1.59 and 0.70 for the official rate and a third on the 4B model (Figure~\ref{fig:norm}). On the 1.7B model, the gap between the best and the last checkpoint is 3.8 points at the official rate and 0.8 at a third.

\emph{A loss-based stopping rule recovers early stopping, not more.} Holding the rate constant until the training loss stops falling (relative decrease below 15\% between consecutive 20-step windows) and then annealing it to zero over 50 steps triggers at steps 114 and 115 with the official rate and ends at 39.8, below a fixed stop at step 100 (40.7); at lr/3 it ends at 40.3 (seed 42), below lr/3 alone. Together, these results fit a steady drift past a better point, whose extent grows with the step, rather than an oscillation around it or a distance from the base model as such.

\section{Matched comparisons}\label{sec:conf}
\paragraph{Micro-batch size changes the outcome at a fixed rate.} The official recipe uses micro-batch 4 with accumulation 2. Micro-batch 1 with accumulation 8 keeps the effective batch at 32 and the learning rate unchanged, yet its final adapter norm is 0.96 instead of 1.24, and it scores 40.9 instead of 38.1 (4B: 60.5 against 56.2). A change that looks like an implementation detail thus acts like a smaller step on both measures, as batch size interacts with the learning rate in SGD~\cite{goyal2017accurate,hoffer2017train,smith2017don}.

\paragraph{Supervising later positions.} Training rollouts are 1,024 tokens while evaluation answers average about 17k, so we tried training on later positions of the trace. Rolling out 4,096 tokens and applying the loss to a random 1,024-token window from positions 1,024 to 3,072 scored 42.5 against 38.1 for OPSD, and 41.1 when the loss covered the first 1,024 tokens. These variants needed micro-batch 1 for memory. Against the micro-batch-1 control (40.9), the window adds 1.6 points, not 4.4, and at nine times the training cost. We then tested the idea at the official micro-batch. In \emph{teacher-prefix continuation}, for half of the samples the teacher with the reference writes the first 1,024 tokens and the student continues up to 2,048 tokens in total, with the loss only on the continuation; the teacher finished within the prefix in 0.3 to 1.1\% of samples and never wrote the boxed answer. It scores 37.1 at the official rate and 38.2 at lr/3, below both baselines on both seeds. When the student writes its own prefix, 46\% of the selected samples end within 1,024 tokens and fall back to the standard loss; this variant scores 40.8 at lr/3. At a matched learning rate and micro-batch, supervision of later positions did not help in any form we tried.

\begin{table}[t]
\centering\small
\caption{Interventions at a matched learning rate, Qwen3-1.7B, final step, mean of 2 seeds unless marked $^\ast$ (seed 42). $\eta_0/2$ is the rate selected on held-out problems (Section~\ref{sec:step}). Gain: over OPSD at the same rate and seeds (seed 42: 37.7 at $\eta_0$, 41.3 at $\eta_0/3$; 41.0 for both seeds at $\eta_0/2$); for weight averaging at $\eta_0/3$, over the final iterate of the same run (41.9). Per-benchmark values in Appendix~\ref{app:methods}.}
\label{tab:matched}
\setlength{\tabcolsep}{4pt}
\begin{tabular}{lcccccc}
\toprule
 & \multicolumn{2}{c}{$\eta_0$ (official)} & \multicolumn{2}{c}{$\eta_0/2$ (held-out)} & \multicolumn{2}{c}{$\eta_0/3$}\\
\cmidrule(lr){2-3}\cmidrule(lr){4-5}\cmidrule(lr){6-7}
Intervention & Score & Gain & Score & Gain & Score & Gain\\
\midrule
None (OPSD) & 38.1 & -- & \textbf{41.0} & -- & \textbf{42.3} & --\\
Micro-batch 1 & 40.9 & +2.8 & -- & -- & -- & --\\
Mid-trace window, 4,096 tokens, micro-batch 1 & 42.5 & +4.4 & -- & -- & -- & --\\
\midrule
Counterfactual branch loss & 40.1 & +2.0 & 39.9 & $-$1.1 & 41.6 & $-$0.7\\
EMA weights and rollouts & 41.1 & +3.0 & 40.1 & $-$0.9 & -- & --\\
Weight averaging$^\ast$ & 40.2 & +2.5 & -- & -- & 40.4 & $-$1.5\\
Plateau-triggered annealing & 39.8 & +1.7 & -- & -- & 40.3$^\ast$ & $-$1.0\\
Norm cap on $B$ & 39.6$^\ast$ & +1.9 & -- & -- & 40.7 & $-$1.6\\
\midrule
Student-prefix continuation & -- & -- & -- & -- & 40.8 & $-$1.5\\
Teacher-prefix continuation & 37.1 & $-$1.0 & 39.0 & $-$2.0 & 38.2 & $-$4.1\\
\midrule
Stop at step 100 & 40.7 & +2.6 & -- & -- & -- & --\\
\bottomrule
\end{tabular}
\end{table}

\paragraph{Matched comparisons.} Table~\ref{tab:matched} collects every intervention. At the official rate, seven of eight improve on OPSD, by 1.7 to 4.4 points. Their gains are comparable to what a lower learning rate gives without any change (+2.9 when chosen on held-out data, +4.2 at lr/3); the largest, the mid-trace window, needs micro-batch 1, which alone gives +2.8. The six interventions that we also ran at lr/3 all fall below lr/3 alone, by 0.7 to 4.1 points. Because lr/3 was the best of three rates on the test benchmarks, we repeated the three interventions closest to published refinements (branch loss, EMA, teacher prefix) at $\eta_0/2$, the rate chosen on held-out problems, with two seeds each: they score 39.9, 40.1 and 39.0 against 41.0 for $\eta_0/2$ alone, so none adds to a rate selected without the test set. (The EMA runs' student weights score 41.3.) On Qwen3-4B the pattern repeats: the branch loss gives 58.6, the mid-trace window 61.3 and the micro-batch-1 control 60.5, against 56.2 for OPSD and 62.5 for lr/3.

\section{Discussion}
\paragraph{What the results say about OPSD.} Two properties of the published recipe shape its behaviour. Its loss does not match the teacher where the teacher is most confident: at over a third of positions it pushes the teacher's top token down, and a rule that keeps the sign of each over-limit term makes the student worse, also at matched final displacement. One reading is that the clip keeps the student close to its own distribution on tokens the teacher strongly prefers, which a student trained on its own rollouts may need; we have not tested this. Its schedule moves the weights in a steady drift past a better point, so where training stops, set mostly by the cumulative learning rate, decides much of the final score, and averaging, early stopping and several refinements recover part of this by ending nearer that point.

\paragraph{Recommendations.} Report the final checkpoint next to any selected one. Choose the learning rate, and any stopping rule, on held-out problems; on our recipe this alone adds 2.9 points. Compare a new method at the same, tuned learning rate, and record implementation details that change the update size, such as the micro-batch. State the backward rule of the loss, including any clipping, since it changes what is learned. Train with at least two seeds.

\section{Conclusion}
The published OPSD loss clips its own teaching signal in a way that reverses it on the teacher's top token at more than a third of positions, and the clip is load-bearing: retaining the gradient of the clipped terms costs 4.7 to 7.4 points, also when the weights move as far. Under the public schedule the weights then drift steadily past a better point, which the customary best-checkpoint report hides. Choosing the learning rate on held-out problems raises the final-checkpoint score by 2.9 points, and once the rate is matched none of the interventions we tested improves on it. Two questions remain open: why a loss that lowers the teacher's top token trains a better student, and whether the same drift appears under full fine-tuning and at larger scale.

\section*{Use of AI assistants}
The experiments in this study were run, and the manuscript was drafted, by AI agents (Claude) under the authors' direction; the authors designed the study, checked the results, and take full responsibility for the content. Research produced in this way is part of what motivates agent-native research artifacts~\cite{liu2026last}.

\section*{Limitations}
We study LoRA training of two Qwen3 models on math, mostly with two seeds and 30-problem benchmarks (re-evaluation varies by up to 1.5 points). We do not explain why the clipped gradient trains a better student; the displacement match holds at the endpoint only; published refinements are proxied, not re-run. Appendix~\ref{app:lim} gives the full list.

\bibliography{reference}

\clearpage
\appendix
\section*{Appendix contents}
\begin{itemize}\setlength{\itemsep}{0pt}
\item Appendix~\ref{app:all}: Scores at every checkpoint, p.~\pageref{app:all}.
\item Appendix~\ref{app:allset}: All settings during training, p.~\pageref{app:allset}.
\item Appendix~\ref{app:seeds}: Seed-level scores on Qwen3-4B, p.~\pageref{app:seeds}.
\item Appendix~\ref{app:diag}: Diagnostics, p.~\pageref{app:diag}.
\item Appendix~\ref{sec:pub}: Comparison with published results, p.~\pageref{sec:pub}.
\item Appendix~\ref{app:config}: Training configuration, p.~\pageref{app:config}.
\item Appendix~\ref{app:val}: Held-out selection by seed, p.~\pageref{app:val}.
\item Appendix~\ref{app:methods}: Intervention details, p.~\pageref{app:methods}.
\item Appendix~\ref{app:clamp}: The clip diagnostics, p.~\pageref{app:clamp}.
\item Appendix~\ref{app:traj}: Weight trajectories, p.~\pageref{app:traj}.
\item Appendix~\ref{app:lim}: Full list of limitations, p.~\pageref{app:lim}.
\item Appendix~\ref{app:norm}: Adapter norm, p.~\pageref{app:norm}.
\end{itemize}
\section{Scores at every checkpoint}\label{app:all}
Tables~\ref{tab:app1} and~\ref{tab:app2} give every evaluated checkpoint as AIME24 / AIME25 / HMMT25. Each entry is the mean of seeds 42 and 123, except lr/2 and lr/10 on Qwen3-1.7B and micro-batch 1 and head on Qwen3-4B (seed 42). The lr/2 row is an earlier seed-42 run (final 40.6); the held-out lr/2 runs of Table~\ref{tab:val} saved checkpoints that were evaluated only at step 300.

\begin{table}[h]
\centering\scriptsize
\setlength{\tabcolsep}{3pt}
\caption{Qwen3-1.7B.}
\label{tab:app1}
\begin{tabular}{lcccccc}
\toprule
Setting & 50 & 100 & 150 & 200 & 250 & 300\\
\midrule
OPSD & 53.2 / 41.7 / 26.9 & 54.0 / 39.0 / 29.0 & 53.2 / 37.8 / 26.5 & 54.0 / 36.8 / 26.2 & 54.0 / 36.8 / 26.1 & 51.2 / 37.2 / 25.7\\
micro-batch 1 & 53.2 / 40.8 / 24.9 & 55.1 / 40.0 / 28.1 & 55.0 / 40.1 / 28.6 & 53.5 / 41.1 / 27.8 & 54.9 / 38.9 / 26.1 & 53.2 / 40.6 / 28.9\\
lr/2 & 48.3 / 38.9 / 25.0 & 56.9 / 39.2 / 24.4 & 60.3 / 42.2 / 25.3 & 54.7 / 42.5 / 29.7 & 54.7 / 40.3 / 26.7 & 52.8 / 41.4 / 27.8\\
lr/3 & 53.2 / 37.5 / 24.6 & 53.5 / 39.2 / 25.8 & 53.2 / 42.9 / 26.7 & 54.4 / 41.7 / 27.2 & 55.4 / 41.7 / 28.2 & 56.7 / 42.2 / 27.9\\
lr/10 & 50.8 / 35.8 / 23.6 & 50.6 / 36.1 / 23.3 & 51.9 / 37.2 / 26.1 & 52.2 / 35.8 / 24.7 & 53.1 / 37.2 / 22.8 & 51.9 / 40.8 / 23.1\\
head & 53.9 / 40.6 / 24.4 & 56.2 / 41.5 / 28.3 & 56.8 / 39.4 / 30.6 & 51.9 / 40.4 / 26.9 & 53.5 / 40.0 / 28.3 & 53.9 / 41.2 / 28.1\\
window & 53.3 / 42.1 / 26.1 & 58.1 / 43.3 / 28.3 & 56.0 / 42.6 / 28.5 & 54.6 / 39.2 / 27.9 & 54.3 / 41.0 / 26.8 & 54.9 / 44.2 / 28.5\\
\bottomrule
\end{tabular}
\end{table}
\begin{table}[h]
\centering\scriptsize
\setlength{\tabcolsep}{3pt}
\caption{Qwen3-4B.}
\label{tab:app2}
\begin{tabular}{lcccccc}
\toprule
Setting & 50 & 100 & 150 & 200 & 250 & 300\\
\midrule
OPSD & 75.3 / 67.1 / 43.5 & 73.9 / 68.8 / 43.8 & 71.9 / 65.4 / 43.8 & 71.8 / 64.0 / 41.9 & 69.7 / 61.0 / 38.8 & 67.8 / 60.3 / 40.4\\
micro-batch 1 & 73.6 / 66.1 / 43.1 & 71.4 / 69.4 / 42.2 & 72.8 / 67.2 / 42.5 & 73.1 / 65.6 / 41.1 & 74.2 / 66.9 / 46.1 & 72.5 / 66.7 / 42.2\\
lr/3 & 74.5 / 67.0 / 44.0 & 74.8 / 66.5 / 44.5 & 74.9 / 67.4 / 44.7 & 76.5 / 66.5 / 43.1 & 73.9 / 67.0 / 42.1 & 74.9 / 68.9 / 43.9\\
head & 78.1 / 66.7 / 42.5 & 75.8 / 66.1 / 46.1 & 73.6 / 68.3 / 43.6 & 73.6 / 69.4 / 40.0 & 71.7 / 66.9 / 43.9 & 72.8 / 63.9 / 45.8\\
window & 74.0 / 67.1 / 45.1 & 76.1 / 67.8 / 47.1 & 74.0 / 68.9 / 45.3 & 73.2 / 67.4 / 44.0 & 75.4 / 65.4 / 42.8 & 73.1 / 68.6 / 42.4\\
\bottomrule
\end{tabular}
\end{table}

\section{All settings during training}\label{app:allset}
\begin{figure}[h]
\centering
\includegraphics[width=\linewidth]{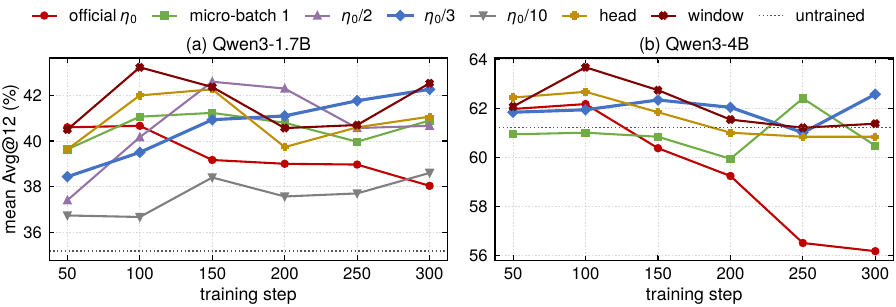}
\caption{Mean Avg@12 of every setting at each checkpoint. Head and window: 4,096-token rollouts with the loss on the first 1,024 tokens or on a random later window. Dotted line: untrained model.}
\label{fig:all}
\end{figure}

\begin{figure}[h]
\centering
\includegraphics[width=\linewidth]{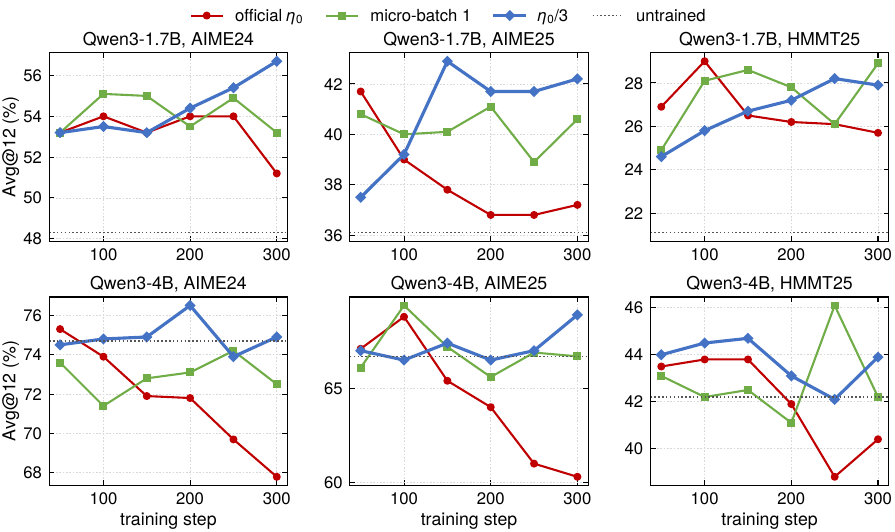}
\caption{Avg@12 per benchmark at every checkpoint. Top: Qwen3-1.7B. Bottom: Qwen3-4B. Seeds are as in Figure~\ref{fig:curves}.}
\label{fig:perbench}
\end{figure}

Figure~\ref{fig:all} adds the settings that the main figures omit. The two 4,096-token variants follow the official recipe in peaking by step 150, and end higher. On the 1.7B model, the official recipe trained for 500 steps declines in the same way on AIME24: 56.9 at step 100, 56.1 at step 200, 48.3 at step 300, 43.1 at step 500. Figure~\ref{fig:perbench} splits the curves of the main settings by benchmark; on both models the official recipe ends below its peak on each of the three.

\section{Seed-level scores on Qwen3-4B}\label{app:seeds}
Table~\ref{tab:seeds} gives both seeds of official OPSD. They decline in the same way: the averages at steps 100 and 300 are 62.5 and 55.2 for seed 42, and 61.8 and 57.1 for seed 123.

\begin{table}[h]
\centering\small
\caption{Official OPSD on Qwen3-4B by seed, AIME24 / AIME25 / HMMT25.}
\label{tab:seeds}
\setlength{\tabcolsep}{3pt}\scriptsize
\begin{tabular}{lcccccc}
\toprule
Seed & 50 & 100 & 150 & 200 & 250 & 300\\
\midrule
42 & 75.3 / 64.7 / 43.9 & 72.8 / 68.6 / 46.1 & 72.5 / 65.6 / 43.6 & 72.2 / 63.1 / 40.0 & 69.2 / 60.3 / 37.8 & 66.9 / 58.6 / 40.0\\
123 & 75.3 / 69.4 / 43.1 & 75.0 / 68.9 / 41.4 & 71.4 / 65.3 / 43.9 & 71.4 / 65.0 / 43.9 & 70.3 / 61.7 / 39.7 & 68.6 / 61.9 / 40.8\\
\bottomrule
\end{tabular}
\end{table}

\section{Diagnostics}\label{app:diag}
For the official recipe run over 500 steps we measured the KL divergence to the base model on student rollouts and the density of the token ``Wait'' (per 10k characters). KL grows from 0.063 at step 100 to 0.392 at step 500 and Wait density from 11.6 to 20.6 (base model 12.6). Training sees the first 1,024 tokens of each rollout and evaluation answers average about 17k tokens.

\section{Comparison with published results}\label{sec:pub}
Table~\ref{tab:pub} places our runs next to the numbers reported by \citet{yang2026matching}, who train on the same 30k OpenThoughts problems with LoRA rank 64, learning rate $5\times10^{-6}$ and effective batch 32, and report Avg@12 at temperature 1.0 with the best of the checkpoints saved every 50 steps. GRPO~\cite{shao2024deepseekmath} is the exception in training budget, with 500 steps and rollouts of up to 16k tokens. Under this \emph{Best} rule, OPSD with a third of the learning rate averages 43.1 on the 1.7B model and 63.9 on the 4B model, above the SFT, GRPO, OPSD, TIP and PAINT averages of that study, and leads the published OPSD on all six benchmark columns. The last row removes checkpoint selection: the step-300 checkpoint scores 42.3 and 62.5, above the best-checkpoint averages of SFT and OPSD at both sizes.

\begin{table}[h]
\centering\small
\caption{Best-checkpoint Avg@12 of published methods and of our runs. Published rows are copied from \citet{yang2026matching}; their means are computed here. Our \emph{Best} rows follow Table~\ref{tab:sel}; the last row is step 300. Bold: highest best-checkpoint score in the table.}
\label{tab:pub}
\setlength{\tabcolsep}{4pt}
\begin{tabular}{lcccccccc}
\toprule
 & \multicolumn{4}{c}{Qwen3-1.7B} & \multicolumn{4}{c}{Qwen3-4B}\\
\cmidrule(lr){2-5}\cmidrule(lr){6-9}
Method & AIME24 & AIME25 & HMMT25 & Mean & AIME24 & AIME25 & HMMT25 & Mean\\
\midrule
\multicolumn{9}{l}{\emph{Published}}\\
SFT & 48.4 & 36.9 & 20.9 & 35.4 & 71.6 & 62.8 & 41.5 & 58.6\\
GRPO & 51.9 & 38.9 & 26.9 & 39.2 & 75.6 & 66.9 & 45.0 & 62.5\\
OPSD & 54.4 & 41.9 & 28.3 & 41.5 & 75.3 & 67.2 & 44.1 & 62.2\\
TIP & 55.8 & 41.9 & 27.2 & 41.6 & 75.8 & \textbf{69.7} & 45.0 & 63.5\\
PAINT & 56.4 & 42.8 & \textbf{29.2} & 42.8 & 75.6 & 66.7 & 44.2 & 62.2\\
\midrule
\multicolumn{9}{l}{\emph{Our runs}}\\
OPSD & 54.9 & 41.7 & 29.0 & 41.9 & 75.3 & 69.0 & 45.0 & 63.1\\
OPSD, lr/3 & \textbf{56.7} & \textbf{43.8} & 28.8 & \textbf{43.1} & \textbf{76.8} & 68.9 & \textbf{46.0} & \textbf{63.9}\\
OPSD, lr/3 (step 300) & 56.7 & 42.2 & 27.9 & 42.3 & 74.9 & 68.9 & 43.9 & 62.5\\
\bottomrule
\end{tabular}
\end{table}

\section{Training configuration}\label{app:config}
\begin{table}[h]
\centering\small
\caption{Configuration of the official recipe. The lower learning rate divides the first row by three.}
\begin{tabular}{ll@{\qquad}ll}
\toprule
Initial learning rate & $5\times10^{-6}$ & LoRA rank, $\alpha$ & 64, 128\\
Schedule & linear to zero & Adapted modules & attention and MLP projections\\
Optimizer & AdamW & Rollout length & 1,024 tokens\\
Steps & 300 & Rollout sampling & temp.\ 1.1, top-$p$ 0.95, top-$k$ 20\\
Effective batch & 32 & Term clip $c$ & 0.05\\
Gradient clipping & 0.1 & Data & 30k OpenThoughts problems\\
\midrule
Evaluation samples & 12 & Evaluation temperature & 1.0\\
Evaluation length & 38,912 tokens & Evaluation mode & thinking\\
\bottomrule
\end{tabular}
\end{table}

\section{Held-out selection by seed}\label{app:val}
\begin{table}[h]
\centering\small
\caption{Held-out AIME22 / AIME23 at step 300 by seed, Qwen3-1.7B. Official and lr/2 runs were trained for this table; lr/3 rows are the runs of the main tables; lr/10 seed 42 was trained for this table. Effective batch is 32 in every run; the GPU layout is 4 GPUs $\times$ micro-batch 4 $\times$ accumulation 2 (official, lr/3), 2 $\times$ 4 $\times$ 4 (lr/2, lr/10 seed 123) or 2 $\times$ 4 $\times$ 4 on another cluster (lr/10 seed 42). A second official seed-42 run with the 2 $\times$ 4 $\times$ 4 layout scored 44.4 / 42.5.}
\begin{tabular}{lccc}
\toprule
Rate & Seed 42 & Seed 123 & Test (seed 42 / 123)\\
\midrule
$\eta_0$ & 43.6 / 40.6 & 44.7 / 40.8 & 37.7 / 38.4\\
$\eta_0/2$ & 49.4 / 44.2 & 46.7 / 45.6 & 41.0 / 41.0\\
$\eta_0/3$ & 48.3 / 44.7 & 47.2 / 42.8 & 41.3 / 43.2\\
$\eta_0/10$ & 43.1 / 40.6 & 41.1 / 40.8 & --\\
Untrained & \multicolumn{2}{c}{40.3 / 40.6} & 35.2\\
\bottomrule
\end{tabular}
\end{table}
The test scores of the held-out lr/2 runs are 55.6 / 41.4 / 26.1 (seed 42) and 52.8 / 41.9 / 28.3 (seed 123) on AIME24 / AIME25 / HMMT25. The official test scores are those of the main runs; the held-out official runs were not evaluated on the test benchmarks.

\section{Intervention details}\label{app:methods}
\paragraph{Counterfactual branch loss.} At 16 positions of each rollout the sampled token is replaced by the teacher's most likely other token, and the student also matches the teacher after that token, with weight $w{=}0.2$ times the teacher probability of the token. The same code with $w{=}0$ scores 39.9.
\paragraph{EMA.} Rollouts are generated from an exponential moving average ($\beta{=}0.99$) of the LoRA parameters, and the averaged parameters are evaluated. The student parameters of the same runs score 38.0 and 38.9 at $\eta_0$, and 41.1 and 41.5 at $\eta_0/2$.
\paragraph{Weight averaging.} The LoRA updates $\Delta W=(\alpha/r)BA$ at steps 50, 100, \dots, 300 are averaged uniformly and merged into the base weights. No subset is selected. The lr/3 run here is a seed-42 rerun with checkpoints every 50 steps and a 2 $\times$ 4 $\times$ 4 layout; its final iterate scores 41.9.
\paragraph{Plateau-triggered annealing.} The rate is held at its initial value. At the first step $t\ge40$ at which the mean loss over steps $t{-}19..t$ is less than 15\% lower than over $t{-}39..t{-}20$, the rate decays linearly to zero over 50 steps and training stops. The thresholds were set from the training loss of one official run, without evaluation. Trigger steps: 114 and 115 (official), 177 and 152 (lr/3).
\paragraph{Norm cap.} After every optimizer step, all LoRA $B$ matrices are rescaled so that their joint Frobenius norm is at most $R$. At lr/3 the cap first binds at step 159.
\paragraph{Teacher- and student-prefix continuation.} For two of every four samples, the first 1,024 tokens are written either by the base model with the reference solution in its context (teacher prefix) or by the current student (student prefix); the student then continues for up to 1,024 tokens from the problem and the prefix, and the loss is computed only on the continuation, with the teacher conditioned on the reference, the prefix and the continuation. A sample falls back to the standard loss if the prefix already contains a final answer or the end of the response. Teacher prefixes fell back in 0.3 to 1.1\% of samples and never contained the boxed reference answer; student prefixes fell back in 46\% of the selected samples.
\begin{table}[h]
\centering\small
\caption{Per-benchmark Avg@12 (AIME24 / AIME25 / HMMT25) of the interventions in Table~\ref{tab:matched}, mean of the listed seeds.}
\setlength{\tabcolsep}{4pt}
\begin{tabular}{llll}
\toprule
Intervention & Rate & Seeds & AIME24 / AIME25 / HMMT25\\
\midrule
Teacher-prefix continuation & $\eta_0$ & 2 & 50.1 / 36.0 / 25.2\\
Teacher-prefix continuation & $\eta_0/3$ & 2 & 53.3 / 37.2 / 24.2\\
Student-prefix continuation & $\eta_0/3$ & 2 & 55.0 / 41.0 / 26.5\\
EMA weights & $\eta_0$ & 2 & 55.4 / 40.4 / 27.5\\
Plateau-triggered annealing & $\eta_0$ & 2 & 53.5 / 38.9 / 27.1\\
Plateau-triggered annealing & $\eta_0/3$ & 1 & 52.8 / 40.6 / 27.5\\
Weight averaging & $\eta_0$ & 1 & 54.7 / 39.7 / 26.1\\
Weight averaging & $\eta_0/3$ & 1 & 54.7 / 39.7 / 26.9\\
Norm cap, $R{=}0.45$ & $\eta_0/3$ & 2 & 54.3 / 42.1 / 25.7\\
Counterfactual branch loss & $\eta_0/2$ & 2 & 54.6 / 39.4 / 25.9\\
EMA weights & $\eta_0/2$ & 2 & 54.1 / 39.8 / 26.6\\
EMA, student weights & $\eta_0/2$ & 2 & 57.1 / 38.6 / 28.2\\
Teacher-prefix continuation & $\eta_0/2$ & 2 & 52.4 / 38.6 / 26.1\\
Weight averaging, second run & $\eta_0$ & 1 & 55.0 / 40.3 / 27.2\\
\quad averaging steps 50--150 & $\eta_0$ & 1 & 56.1 / 40.3 / 27.2\\
\quad checkpoint at step 150 & $\eta_0$ & 1 & 56.4 / 38.9 / 28.6\\
\quad final iterate of that run & $\eta_0$ & 1 & 51.7 / 38.1 / 27.2\\
\quad averaging steps 200--300 & $\eta_0$ & 1 & 53.1 / 37.5 / 26.9\\
Sign-preserving bound & $\eta_0$ & 2 & 46.0 / 31.5 / 22.6\\
Sign-preserving bound & $\eta_0/2$ & 2 & 49.0 / 32.2 / 22.8\\
Sign-preserving bound, matched displacement & $4.1\times10^{-6}$ & 2 & 46.0 / 33.2 / 21.5\\
\bottomrule
\end{tabular}
\end{table}
Evaluation noise: the student-prefix seed-42 adapter was evaluated twice with independent samples and scored 40.3 and 41.8; the plateau-annealing official seed-42 adapter scored 40.1 and 40.8. Table~\ref{tab:matched} uses the first evaluation of each.

\section{The clip diagnostics}\label{app:clamp}
For each checkpoint we sample 8 batches of 32 responses from the checkpoint's own adapter (234k to 248k loss positions), compute the loss of Equation~\ref{eq:loss} with and without the clip, and take gradients with respect to the LoRA parameters with the micro-batch weighting of training. Logits come from the bf16 model with the softmax in fp32. The sign-preserving bound multiplies each term $\ell_v>c$ by the constant $c/\ell_v$ (gradient stopped) and leaves terms $\ell_v\le c$ unchanged, so the loss value equals that of the clip. Its runs use 2 GPUs $\times$ micro-batch 4 $\times$ accumulation 4 and gradient clipping 0.1, which binds only in the first 10 steps. Per seed at $\eta_0$: 33.4 (seed 42) and 33.3 (seed 123) on the test benchmarks; AIME22 36.1 and 34.7, AIME23 36.9 and 35.3. At $\eta_0/2$: 34.2 and 35.2 on the test benchmarks; AIME22 38.9 and 41.4, AIME23 38.3 and 37.2. With the rate raised to $4.1\times10^{-6}$ to match the clip's final displacement: 33.6 and 33.5 on the test benchmarks; final $\|\Delta W_{300}\|$ 0.829 and 0.838 against 0.818 and 0.818 for the two clipped $\eta_0/2$ runs, and 0.59 against 0.42 at step 50. On the final adapter of the seed-42 run, 31\% of positions have an over-limit term and the teacher's top token is over the limit at 22\%; at those positions the bounded gradient raises its logit at 43\%. Older ablations with other clip values were evaluated on AIME24 only and with one seed, so we do not use them.

\section{Weight trajectories}\label{app:traj}
For each saved checkpoint we form $\Delta W_k=(\alpha/r)B_kA_k$ for every adapted matrix and use the Frobenius inner product summed over matrices. Table~\ref{tab:traj} gives, per run (seed 42, 2 GPUs $\times$ micro-batch 4 $\times$ accumulation 4), the norm of each segment $\Delta W_k-\Delta W_{k-50}$, the cosine between successive segments, and the ratio of the summed segment lengths from step 150 to 300 to the straight-line distance. Checkpoint spacing of 50 steps hides any faster reversal.
\begin{table}[h]
\centering\small
\caption{Measured LoRA trajectories, Qwen3-1.7B, seed 42.}
\label{tab:traj}
\setlength{\tabcolsep}{3.5pt}
\begin{tabular}{lcccccc}
\toprule
Rate & \multicolumn{6}{c}{$\|\Delta W_k-\Delta W_{k-50}\|$, $k=50,\dots,300$}\\
\midrule
$\eta_0$ & 0.657 & 0.447 & 0.351 & 0.236 & 0.135 & 0.045\\
$\eta_0/3$ & 0.310 & 0.173 & 0.132 & 0.093 & 0.057 & 0.020\\
$\eta_0/10$ & 0.104 & 0.079 & 0.057 & 0.038 & 0.022 & 0.007\\
\midrule
 & \multicolumn{5}{c}{cosine of successive segments} & path/line, 150--300\\
\midrule
$\eta_0$ & $+0.31$ & $+0.67$ & $+0.74$ & $+0.80$ & $+0.81$ & 1.07\\
$\eta_0/3$ & $+0.65$ & $+0.73$ & $+0.84$ & $+0.91$ & $+0.90$ & 1.03\\
$\eta_0/10$ & $+0.96$ & $+0.94$ & $+0.94$ & $+0.95$ & $+0.93$ & 1.02\\
\bottomrule
\end{tabular}
\end{table}
The final norms $\|\Delta W_{300}\|$ are 1.303, 0.611 and 0.291. The cosine between the final updates of the $\eta_0$ and $\eta_0/3$ runs is 0.036, between $\eta_0$ and $\eta_0/10$ 0.018, and no pair of checkpoints of the $\eta_0$ and $\eta_0/3$ runs exceeds 0.037.

\section{Full list of limitations}\label{app:lim}
\begin{itemize}\setlength{\itemsep}{1pt}
\item Each benchmark has 30 problems (3.3 points per problem at one sample); two evaluations of one adapter differed by up to 1.5 points on the mean; most settings use two seeds.
\item The explanation in Section~\ref{sec:fluct} is the account most consistent with our interventions, not an isolated cause; the trajectories are measured at 50-step spacing, which hides faster reversals, and the weight-averaging contrasts use one seed per rate.
\item We do not explain why the clipped gradient trains a better student, and the displacement match of the bounded variant holds at the endpoint only.
\item Held-out selection picks half the official rate, 1.3 test points below a third.
\item Held-out runs use different GPU layouts at the same effective batch (Appendix~\ref{app:val}); the $\eta_0/2$ runs all use 2 GPUs $\times$ micro-batch 4 $\times$ accumulation 4.
\item We do not isolate why micro-batch 1 yields a smaller update at the same rate and effective batch.
\item The mid-trace window was not run at the lower rate.
\item Training rollouts are 1,024 non-thinking tokens; evaluation uses thinking mode.
\item The clip diagnostics use one seed and one rollout set per checkpoint.
\item The published refinements were not re-run; Table~\ref{tab:matched} tests analogous changes.
\item The study covers math data, Qwen3 models of 1.7B and 4B parameters, and LoRA.
\end{itemize}

\section{Adapter norm}\label{app:norm}
\begin{figure}[h]
\centering
\includegraphics[width=\linewidth]{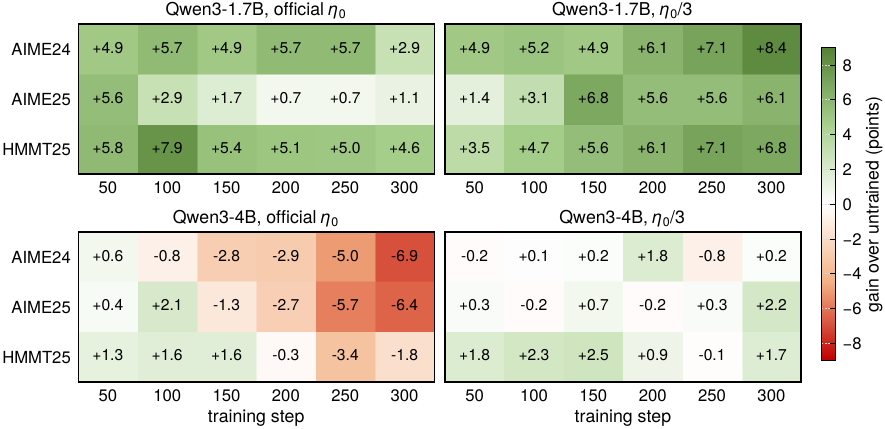}
\caption{Gain over the untrained model (points) at every checkpoint, per benchmark, for the official rate and lr/3 (mean of 2 seeds).}
\label{fig:heat}
\end{figure}

Table~\ref{tab:norm} lists the norm of the LoRA $B$ matrices at step 300 next to the best and final averages that Figure~\ref{fig:norm} plots. Figure~\ref{fig:heat} breaks the gain over the untrained model down by benchmark and checkpoint: under the official rate the 4B gains on AIME24 and AIME25 are negative at every checkpoint from step 150 on, while under lr/3 they stay between $-0.8$ and $+2.5$.
\begin{table}[h]
\centering\small
\caption{Norm of the LoRA $B$ matrices at step 300, best average over six checkpoints, and final average. Mean of 2 seeds; lr/2 and lr/10 on 1.7B and micro-batch 1 on 4B are seed 42.}
\label{tab:norm}
\begin{tabular}{llcccc}
\toprule
Model & Setting & Norm & Best avg & Final avg & Drop\\
\midrule
1.7B & OPSD (official) & 1.24 & 41.9 & 38.1 & 3.8\\
1.7B & micro-batch 1 & 0.96 & 42.7 & 40.9 & 1.8\\
1.7B & lr/2 & 0.82 & 44.2 & 40.6 & 3.6\\
1.7B & lr/3 & 0.61 & 43.1 & 42.3 & 0.8\\
1.7B & lr/10 & 0.29 & 40.0 & 38.6 & 1.4\\
4B & OPSD (official) & 1.59 & 63.1 & 56.2 & 6.9\\
4B & micro-batch 1 & 1.34 & 63.2 & 60.5 & 2.7\\
4B & lr/3 & 0.70 & 63.9 & 62.5 & 1.4\\
\bottomrule
\end{tabular}
\end{table}

\end{document}